\documentclass[letterpaper]{article} 
\usepackage{aaai2027}  
\usepackage[hyphens]{url}  
\usepackage{graphicx} 
\usepackage{natbib}  
\usepackage{caption} 
\usepackage{algorithm}
\usepackage{algorithmic}
\usepackage{amsmath}
\usepackage{xcolor}
\newcommand{\ci}[2]{{\color{black!55}\footnotesize[#1,\,#2]}}
\usepackage{newfloat}
\usepackage{listings}
\DeclareCaptionStyle{ruled}{labelfont=normalfont,labelsep=colon,strut=off} 
\floatstyle{ruled}
\newfloat{listing}{tb}{lst}{}
\floatname{listing}{Listing}

\usepackage{booktabs}

\title{Reconstructing Corporate Climate Disclosure Scores from Public Rules and Coarse Labels}
\author{
    Lei Zhang\textsuperscript{\rm 1,2},
    Di Wang\textsuperscript{\rm 1,2,3}\corresponding,
    Yi Wu\textsuperscript{\rm 1,4},
    Yan Zhang\textsuperscript{\rm 1},
    Zhiqi Shen\textsuperscript{\rm 1,3}
}
\affiliations{
    \textsuperscript{\rm 1}Alibaba-NTU Global e-Sustainability CorpLab (ANGEL), Nanyang Technological University (NTU), Singapore\\
    \textsuperscript{\rm 2}Jinan-NTU Green Technology Research Institute (GreenTRI), Jinan, China\\
    \textsuperscript{\rm 3}Joint NTU-UBC Research Centre of Excellence in Active Living for Healthy Longevity (LILY), NTU, Singapore\\
    \textsuperscript{\rm 4}School of Social Sciences, Nanyang Technological University, Singapore\\

    \{lei.z, wangdi, yiwu, zhang.yan, zqshen\}@ntu.edu.sg
}

\begin{document}

\maketitle

\begin{abstract}
Carbon Disclosure Project (CDP) operates the world's largest corporate environmental disclosure system, and its climate scores, which assess self-reported disclosures and climate management practices, inform investment and procurement decisions. Each score involves hundreds of interdependent criteria across four ordered levels. Automating this process presents two challenges: 1) fine-grained public scoring rules are paired with coarse company-level supervision, with no intermediate scoring outcomes available, and 2) scoring requires heterogeneous operations, ranging from deterministic rule execution to semantic judgments under partial evidence. We present PRISM-CDP, which combines explicit execution of public scoring rules with evidence-grounded interval modeling and company-level calibration to reconstruct official scores under coarse supervision. It compiles scoring rules into an executable graph, represents deterministic outcomes as singleton intervals, and uses quotation-validated LLM judgments to narrow unresolved score intervals. These intervals propagate through the scoring hierarchy into a company-level process state, from which a probabilistic calibrator learns the mapping to official scores, including the effects of published thresholds and essential criteria not yet encoded in the graph. On a corpus of 4,312 companies, PRISM-CDP achieves higher ordinal agreement with official scores than baselines based on metadata, response text, disclosure coverage, and an LLM-generated rubric, with its best variant significantly outperforming the strongest baselines. Further analyses demonstrate that process-aligned interval representations provide predictive information beyond disclosure coverage and remain effective with limited training labels.
\end{abstract}


\section{Introduction}

Carbon Disclosure Project (CDP) operates the world's largest corporate environmental disclosure system, with over 23,000 companies reporting environmental information \cite{cdp2025scores}. Its scores, which assess disclosure and environmental management practices based on self-reported responses \cite{cdp2024scoringintro}, inform investment and procurement decisions \cite{cohen2023institutional}. CDP disclosure has also been linked to firm valuation and incentives for corporate transparency \cite{matsumura2014firm,matisoff2013different}. Inconsistencies in self-reported emissions \cite{cohen2026widespread,klaassen2021harmonizing}, limited accountability for expired emissions targets \cite{jiang2025limited}, and divergence across ESG ratings \cite{berg2022aggregate} highlight the need for transparent assessment. To produce a Climate Change score, CDP evaluates hundreds of questionnaire items across four ordered levels: Disclosure, Awareness, Management, and Leadership (DAML). Item applicability depends on responses and sector, aggregation uses category weights, and the final score is assigned according to level thresholds and essential criteria. A single company-level score thus summarizes many interdependent local scoring decisions.

Prior work on climate disclosures has automated individual tasks, including questionnaire completion, report assessment, metric extraction, transition plan evaluation, and cheap-talk detection \cite{spokoyny2023towards,ni2023chatreport,mishra2024statements,colesanti2025using,bingler2022cheap}. \citet{chuang2025judging} used an LLM-as-a-Judge to score emissions targets and progress, but validation was limited to A-List membership because CDP does not release question-level scores. Reconstructing company-level scores using the public scoring methodology without intermediate scoring labels remains underexplored.

Automating this process presents two central challenges. 1) \textit{Fine-grained scoring rules with coarse supervision.} CDP publishes its question-level criteria, category weights, level thresholds, and essential criteria \cite{cdp2024scoringintro,cdp2024essential}, but the outcomes of applying these rules to individual companies, including question-level points, semantic judgments, and category scores, are not publicly available. Only one final score per company is available for supervision, leaving a substantial gap between the granularity of the scoring process and that of the observed labels. 2) \textit{Heterogeneous scoring under partial evidence.} Some criteria can be evaluated deterministically from selections, numerical values, tables, and routing conditions, whereas others require semantic interpretation or supporting documents that may be unavailable. A scoring representation must therefore preserve the information derived from public rules and available evidence while retaining uncertainty about unresolved local scores.

To address these challenges, we introduce \textbf{PRISM-CDP}, \textbf{P}ublic \textbf{R}ule Guided \textbf{I}nterval and \textbf{S}emantic \textbf{M}odeling for \textbf{CDP} Scoring. PRISM-CDP combines explicit execution of public scoring rules with evidence-grounded interval modeling and company-level calibration to reconstruct official scores under coarse supervision. It first compiles applicability, dependency, and weighting rules into an executable scoring graph, specifying which local scores contribute and how they are aggregated. Criteria that can be resolved by the compiled rules are evaluated deterministically, while those requiring semantic interpretation are assessed by an LLM whose supporting quotations are validated against the source responses. We represent local scores as intervals: deterministic outcomes yield singleton intervals, while accepted semantic judgments can only tighten existing bounds. These intervals are propagated through the scoring hierarchy to construct a company-level process state. A probabilistic calibrator then learns the mapping from this state to official scores, including the effects of published thresholds and essential criteria not yet encoded in the graph. By retaining the rules and evidence underlying local scores, together with their resolution status, PRISM-CDP provides a traceable representation of the scoring process alongside each final score prediction.
Our contributions are threefold.
\begin{itemize}
    \item We formulate CDP assessment as a hierarchical scoring problem under public rule constraints and company-level supervision, and construct a process-aligned corpus linking 4,312 official scores to 1.3M company--question cells.
    \item We propose PRISM-CDP, which compiles public scoring rules into an executable graph, integrates deterministic scoring and evidence-grounded semantic judgments through interval modeling, and propagates local score intervals through the scoring hierarchy to derive a process state for company-level calibration.
    \item Experiments show that PRISM-CDP achieves higher ordinal agreement with official scores than baselines based on response text, disclosure coverage, and LLM-generated rubrics. Further analyses highlight the predictive value of process-aligned interval representations beyond disclosure coverage and the effectiveness of PRISM-CDP with limited training labels.
\end{itemize}

\begin{figure*}
    \centering
    \includegraphics[width=1\linewidth]{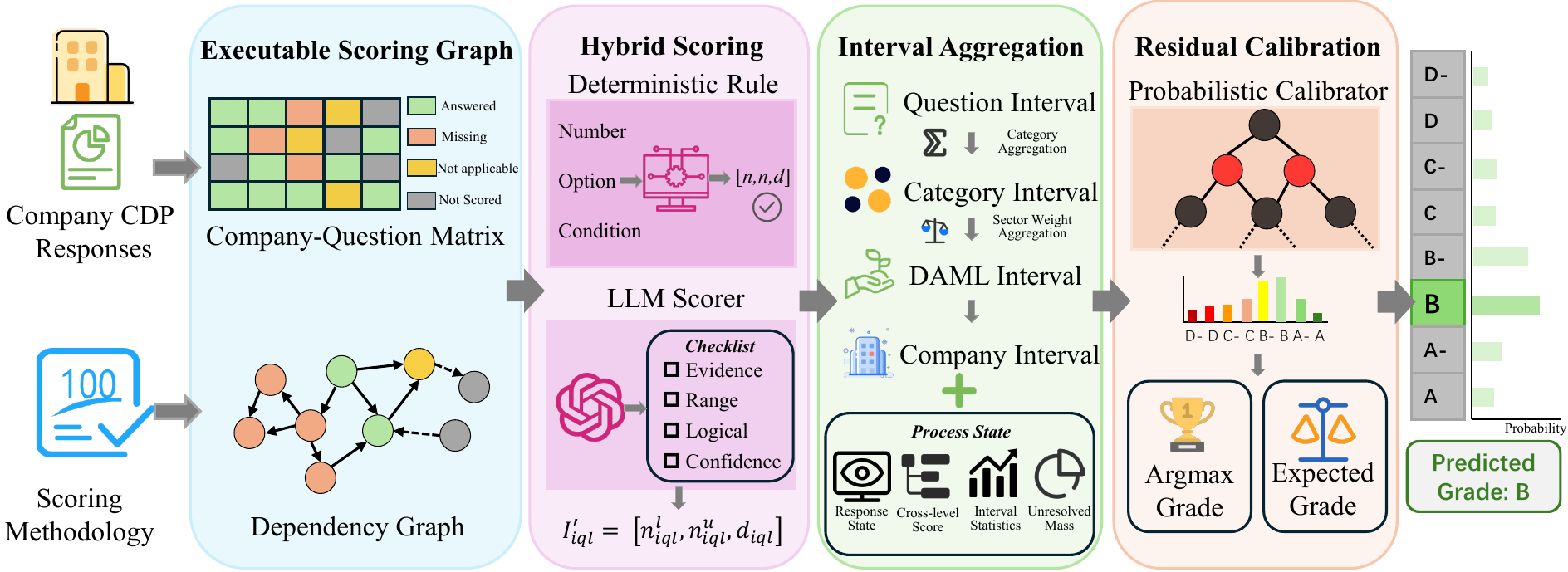}
    \caption{Overview of PRISM-CDP. An executable scoring graph, evidence-grounded interval scoring, hierarchical aggregation, and company-level calibration enable official score reconstruction.}
    \label{fig:pipline}
\end{figure*}

\section{Related Work}

\subsection{Climate Disclosure Assessment}

Recent studies have explored the application of LLMs to ESG analysis \cite{HeZWYZZWLXWLM25,01990H0W0LM25}, with research on climate disclosures spanning information extraction and criterion-based assessment. For disclosure preparation, \citet{spokoyny2023towards} aligned unstructured report text with CDP questionnaire items to support semi-automated questionnaire completion, and \citet{mishra2024statements} extracted ESG metrics from report tables. For disclosure assessment, \citet{ni2023chatreport} developed an LLM-based tool to evaluate reports against the TCFD framework, \citet{colesanti2025using} assessed climate transition plans against expert-defined indicators, and \citet{bingler2022cheap} detected cheap talk in climate risk disclosures. More specifically, \citet{chuang2025judging} used an LLM-as-a-Judge to score emissions targets and progress, with validation limited to A-List membership because CDP does not release question-level scores. While these studies address complementary aspects of climate disclosure analysis, reconstructing official company-level scores presents a distinct challenge: integrating local scoring decisions through the published scoring hierarchy under company-level supervision.

\subsection{Rubrics and Coarse Supervision}

Automated scoring has been extensively studied in educational assessment, where models have progressed from prompt-specific scoring to cross-prompt assessment of individual essay traits \cite{ridley2021automated}, with recent studies highlighting the importance of scoring reliability across demographic groups \cite{yang2024unveiling}. Related research investigates how LLMs operate under explicit criteria and structured guidance \cite{YuHZZM26}. LLM-as-a-Judge methods evaluate outputs against specified criteria \cite{zheng2023judging}, incorporating techniques such as chain-of-thought reasoning and form filling \cite{liu2023geval}. Checklist-based approaches further decompose instructions into individual criteria and aggregate their satisfaction into a reward \cite{viswanathan2025checklists}. Another relevant direction concerns learning and evaluation under limited supervision. Scalable oversight investigates how reliable judgments can be obtained beyond the capabilities of human supervisors \cite{bowman2022measuring}, while weak-to-strong generalization explores whether weaker models can elicit the capabilities of stronger models \cite{burns2023weak}. CDP scoring brings together structured assessment and coarse supervision in a setting where the scoring rules are externally specified, with explicit dependencies, hierarchical aggregation, and sector-specific weighting. PRISM-CDP exploits this structure through explicit rule execution and evidence-grounded interval modeling, using company-level supervision to learn the mapping from the resulting scoring state to official scores.

\section{PRISM-CDP}
PRISM-CDP reconstructs official CDP scores in four stages. (i) The executable scoring graph encodes applicability, dependency, and aggregation rules. (ii) Hybrid local scoring evaluates criteria through deterministic rule execution and evidence-grounded LLM judgments. (iii) Interval aggregation propagates local score intervals through the scoring hierarchy into a company-level process state. (iv) Residual calibration learns the mapping from this state to official scores. Figure~\ref{fig:pipline} provides an overview.

\subsection{Problem Formulation}

Let $\{(X_i, s_i, y_i)\}_{i=1}^{N}$ denote the training data, where $X_i = \{x_{iq}\}_{q \in \mathcal{Q}}$ is the response evidence of company $i$, $s_i \in \mathcal{S}$ its sector, and $y_i \in \{0,\ldots,7\}$ is its official score on an eight-point ordinal scale from D$-$ to A. Each question $q$ belongs to category $c(q)$ and is scored at up to four ordered levels $\mathcal{L} = \{\mathrm D, \mathrm A, \mathrm M, \mathrm L\}$. At each level, a company--question cell has an unobserved numerator $n_{iq\ell}$ (points awarded) and denominator $d_{iq\ell} \in \{0, m_{q\ell}\}$ (points available), where $m_{q\ell}$ is the maximum available points.

Question applicability depends on the company's sector and the responses and scores of prerequisite questions:
\begin{equation}
a_{iq} = A\big(q, s_i, \{x_{iq'}, n_{iq'\ell'}\}_{q' \in \mathrm{pre}(q),\, \ell' \in \mathcal L}; G\big) \in \{0,1\}.
\label{eq:applicability}
\end{equation}
The applicability indicator determines the available points, while $f_R$ specifies the awarded points under the local scoring rules:
\begin{equation}
d_{iq\ell} = a_{iq}\, m_{q\ell}, \qquad n_{iq\ell} = f_R(x_{iq}, \ell; G).
\label{eq:denominator}
\end{equation}
Awarded and available points are aggregated within each category and level:
\begin{equation}
N_{ic\ell} = \!\!\sum_{q:c(q)=c}\!\! n_{iq\ell}, \qquad
D_{ic\ell} = \!\!\sum_{q:c(q)=c}\!\! d_{iq\ell}.
\label{eq:category-pool}
\end{equation}
The level score is a weighted sum of category-level point ratios, with weights $w_{ic\ell} \ge 0$ summing to one:
\begin{equation}
\mathrm{Score}_{i\ell} = \sum_{c \in \mathcal C} w_{ic\ell}\,
\frac{N_{ic\ell}}{D_{ic\ell}},
\label{eq:level-score}
\end{equation}
where categories with $D_{ic\ell}=0$ are excluded and the remaining weights are renormalized. Management and Leadership use sector-specific weights, while Disclosure and Awareness weight categories by their share of available points. The level scores, thresholds $\tau=\{\tau_\ell\}$, and essential-criteria outcomes $E_i$, which may cap the final score, determine $y_i = T(\{\mathrm{Score}_{i\ell}\}_{\ell \in \mathcal L}, E_i;\, \tau)$.

Let $\mathcal M = (G, R, c, W)$ denote CDP's public scoring methodology. The maxima $m_{q\ell}$, thresholds $\tau_\ell$, and essential criteria are public \cite{cdp2024scoringintro,cdp2024essential}, but only $y_i$ provides supervision, while $n_{iq\ell}$, category and level scores, and $E_i$ remain latent. PRISM-CDP determines the available points and represents local scores as intervals constrained by $R$ and $X_i$. These intervals are aggregated into a process state $v_i = \Phi(X_i, s_i, \mathcal M)$, from which a probabilistic calibrator learns the mapping $p_\theta(y_i \mid v_i)$ to official scores, including the effects of published thresholds and essential criteria not yet encoded in $G$ and other unresolved components of $T$.

\subsection{Executable Scoring Graph}

We compile the questionnaire, scoring methodology, category map, and sector weight tables offline into a directed acyclic scoring graph $G$ governing the evaluation of company--question cells. An edge from $q'$ to $q$ indicates that a rule for $q$ depends on the response or awarded points of $q'$ (Eq.~\eqref{eq:applicability}). The sector $s_i$ enters routing through Eq.~\eqref{eq:applicability} and determines the applicable routing branches. We evaluate the graph in topological order, processing prerequisite cells before their dependent cells.

Evaluating each cell determines its applicability $a_{iq}$ and available points $d_{iq\ell}$, together with a status $\rho_{iq}$ recording whether the cell is answered, missing, not applicable, or not scored. Cells with $a_{iq}=0$ contribute neither awarded nor available points. Under CDP rules, an applicable unanswered question receives zero points \cite{cdp2024scoringintro}. To accommodate potentially unavailable response evidence in our corpus, we represent empty applicable cells by the numerator range $[0, d_{iq\ell}, d_{iq\ell}]$, with zero credit as the lower bound and the available points as the upper bound.

\subsection{Hybrid Local Scoring}

CDP scoring involves both deterministic and semantic criteria. Numerical thresholds, option combinations, and explicit conditions are evaluated deterministically using the deterministic rules in $R$, whereas criteria concerning strategy, governance, or target quality require semantic interpretation. PRISM-CDP combines rule execution with LLM-based semantic judgments to bound the awarded points $n_{iq\ell}$.

Each applicable cell ($a_{iq}=1$) at level $\ell$ is represented by an interval over its awarded points, with a fixed denominator:
\begin{equation}
I_{iq\ell} = [n^l_{iq\ell},\, n^u_{iq\ell},\, d_{iq\ell}].
\label{eq:interval-def}
\end{equation}
Scores determined by $R$ yield singleton intervals $[n_{iq\ell}, n_{iq\ell}, d_{iq\ell}]$, while those requiring semantic interpretation are initialized to their full range $[0, d_{iq\ell}, d_{iq\ell}]$.

For each semantic cell and level, the LLM produces a point estimate $\widehat n_{iq\ell}$ and a satisfaction label (satisfied, partially satisfied, or not satisfied). We translate the judgment into a directional bound: a positive judgment yields $B_{iq\ell} = [\widehat n_{iq\ell}, d_{iq\ell}, d_{iq\ell}]$, whereas a negative judgment yields $B_{iq\ell} = [0, \widehat n_{iq\ell}, d_{iq\ell}]$. We set $V_{iq\ell}=1$ if the supporting quotation appears in the cited response field, the estimate lies within the available points, and the label is consistent with the estimate and resolved predecessors. Given confidence $\gamma_{iq\ell}$, we update the interval as
\begin{equation}
I'_{iq\ell} =
\begin{cases}
I_{iq\ell} \cap B_{iq\ell}, &
V_{iq\ell}=1,\ \gamma_{iq\ell} \ge \gamma_0, \\[1mm]
I_{iq\ell}, & \text{otherwise},
\end{cases}
\label{eq:interval-update}
\end{equation}
where the intersection operates on the numerator bounds: $[l,u,d] \cap [\widehat l,\widehat u,d] = [\max(l,\widehat l), \min(u,\widehat u), d]$. Accepted judgments can only tighten existing bounds, while rejected or low-confidence judgments leave the interval unchanged.

\subsection{Interval Aggregation}

Within each category and level, we aggregate question-level intervals by summing  numerator bounds and denominators:
\begin{equation}
[l_1,u_1,d_1] \oplus [l_2,u_2,d_2] = [l_1{+}l_2,\, u_1{+}u_2,\, d_1{+}d_2],
\label{eq:oplus}
\end{equation}
which, applied to the applicable cells of each category, yields $I_{ic\ell} = [N^l_{ic\ell}, N^u_{ic\ell}, D_{ic\ell}]$, the interval counterpart of Eq.~\eqref{eq:category-pool}. As in Eq.~\eqref{eq:level-score}, we normalize before weighting, excluding categories with $D_{ic\ell}=0$ and renormalizing the rest. With fixed denominators and non-negative weights, $\mathrm{Score}_{i\ell}$ is non-decreasing in each $n_{iq\ell}$ and is bounded by
\begin{equation}
\big[\mathrm{Score}^l_{i\ell},\, \mathrm{Score}^u_{i\ell}\big] =
\Big[\sum_{c \in \mathcal C} w_{ic\ell}\frac{N^l_{ic\ell}}{D_{ic\ell}},\;
     \sum_{c \in \mathcal C} w_{ic\ell}\frac{N^u_{ic\ell}}{D_{ic\ell}}\Big].
\label{eq:weighted-agg}
\end{equation}
When all question-level intervals are singletons, both bounds coincide with the level score in Eq.~\eqref{eq:level-score}.

For $d>0$, the normalization $\psi([l,u,d]) = (l/d,\ u/d,\ (u-l)/d)$ represents an interval by its lower score share, upper score share, and unresolved mass. The process state concatenates these category-level features, the level bounds $\mathrm{Score}^{l,u}_{i\ell}$ from Eq.~\eqref{eq:weighted-agg}, and auxiliary summaries $h_i$ of response statuses, cross-level gaps, and denominators:
\begin{equation}
v_i = \operatorname{Concat}\big(\{\psi(I_{ic\ell})\}_{c,\ell},\
\{\mathrm{Score}^{l,u}_{i\ell}\}_{\ell \in \mathcal L},\ h_i\big).
\label{eq:process-state}
\end{equation}
This representation distinguishes companies with identical resolved scores but different unresolved uncertainty.

\subsection{Residual Calibration and Decision}

Given the company-level process state $v_i$, PRISM-CDP learns a residual probabilistic mapping to official scores, accounting for the effects of published thresholds and essential criteria not yet encoded in the graph:
\begin{equation}
p_\theta(k \mid v_i), \qquad k \in \{0,\ldots,7\}.
\label{eq:calibrator}
\end{equation}
This mapping can be modeled by any probabilistic classifier. We use gradient-boosted trees (GBT) by default to capture nonlinear interactions among category shares, level bounds, and unresolved mass. The scoring graph and its aggregation rules remain fixed during calibrator training.

Argmax decoding selects the score with the highest predicted probability:
\begin{equation}
\widehat y_i^{\,\mathrm{argmax}} = \arg\max_k\, p_\theta(k \mid v_i).
\label{eq:argmax-decision}
\end{equation}
Expected-score decoding instead rounds the posterior mean to the nearest integer, minimizing expected squared error under the predicted distribution:
\begin{equation}
\widehat y_i^{\,\mathrm{exp}} = \operatorname{round}\Big(\sum_{k=0}^{7} k\,
p_\theta(k \mid v_i)\Big).
\label{eq:ord-decision}
\end{equation}
This decoding rule can reduce large ordinal errors at the expense of exact-match accuracy.

\begin{table}[t]
\centering
\footnotesize
\setlength{\tabcolsep}{5pt}
\begin{tabular}{@{}l r r@{}}
\toprule
 & Count & \% \\
\midrule
\multicolumn{3}{@{}l}{\textit{Corpus}} \\
Companies with official scores & 4,312 & \\
Questions / scoring categories / sectors & 304 / 18 / 18 & \\
Company--question cells & 1,310,848 & 100.0 \\
\midrule
\multicolumn{3}{@{}l}{\textit{Cell resolution}} \\
Routed out by public rules & 767,462 & 58.5 \\
\quad Not applicable & 642,414 & 49.0 \\
\quad Not scored & 125,048 & 9.5 \\
Applicable but unanswered & 119,168 & 9.1 \\
Answered and scored & 424,218 & 32.4 \\
\quad Deterministic rules & 329,942 & 25.2 \\
\quad Semantic judgment & 94,276 & 7.2 \\
\bottomrule
\end{tabular}
\caption{Composition of the CDP 2024 dataset.}
\label{tab:dataset}
\end{table}

\begin{table*}[t]
\centering
\small
\setlength{\tabcolsep}{5.5pt}
\begin{tabular}{@{}l ll c c c c@{}}
\toprule
Method & Acc.\,$\uparrow$ & QWK\,$\uparrow$ & Ord.\ MAE\,$\downarrow$ & Severe Err.\,$\downarrow$ & Brier\,$\downarrow$ & ECE\,$\downarrow$ \\
\midrule
\multicolumn{7}{@{}l}{\textit{Baselines without CDP's content criteria}} \\
\mbox{\textsc{Majority}} & 0.416\,\ci{.382}{.451} & 0.000 & 1.269 & 0.465 & 1.169 & 0.584 \\
\mbox{\textsc{Meta-GBT}} & 0.410\,\ci{.375}{.440} & 0.163\,\ci{.112}{.219} & 1.258 & 0.471 & 0.735 & 0.050 \\
\mbox{\textsc{Cov-NC}} & 0.331\,\ci{.302}{.370} & 0.652\,\ci{.609}{.686} & 1.087 & 0.325 & -- & -- \\
\mbox{\textsc{Cov-GBT}} & 0.583\,\ci{.549}{.617} & 0.745\,\ci{.709}{.780} & 0.709 & 0.260 & 0.558 & 0.085 \\
\mbox{\textsc{Text-NB}} & 0.425\,\ci{.391}{.457} & 0.643\,\ci{.605}{.684} & 0.976 & 0.281 & 1.138 & 0.568 \\
\mbox{\textsc{Text-GBT}} & 0.611\,\ci{.579}{.645} & 0.739\,\ci{.704}{.772} & 0.668 & 0.257 & 0.534 & 0.083 \\
\midrule
\multicolumn{7}{@{}l}{\textit{Alternative-structure baseline}} \\
\mbox{\textsc{Rubric-GBT}} & 0.601\,\ci{.567}{.632} & 0.736\,\ci{.696}{.769} & 0.696 & 0.265 & 0.558 & 0.058 \\
\midrule
\multicolumn{7}{@{}l}{\textit{PRISM-CDP (ours)}} \\
PRISM-CDP (LR) & 0.625\,\ci{.591}{.656} & 0.774\,\ci{.739}{.802} & 0.639 & 0.238 & 0.532 & 0.055 \\
PRISM-CDP (HistGBT) & 0.641\,\ci{.608}{.674} & 0.767\,\ci{.729}{.801} & 0.617 & 0.222 & 0.501 & \textbf{0.028} \\
PRISM-CDP (GBT) & 0.653\,\ci{.619}{.685} & \textbf{0.790}\,\ci{.756}{.821} & 0.588 & \textbf{0.214} & 0.498 & 0.063 \\
PRISM-CDP (Ensemble) & \textbf{0.660}\,\ci{.625}{.692} & 0.789\,\ci{.754}{.819} & \textbf{0.582} & 0.215 & \textbf{0.486} & 0.032 \\
\bottomrule
\end{tabular}
\caption{Score prediction on the CDP 2024 Climate Change test set (864 companies).
Brackets give 95\% company-level bootstrap intervals, and the best result per
column is in \textbf{bold}.}
\label{tab:main_results}
\end{table*}

\section{Experiments}

\subsection{Experimental Setup}

\paragraph{Data.} Our corpus includes all companies in the licensed CDP 2024 dataset with both a Climate Change response and an official score. Table~\ref{tab:dataset} summarizes the complete company--question grid, retaining answered and unanswered cells. Routing excludes 58.5\% of cells, and 9.1\% are applicable but unanswered. Deterministic rules resolve 77.8\% of the 32.4\% containing responses, leaving 94,276 semantic cells. Hundreds of thousands of local scoring decisions are thus supervised by 4,312 company-level labels. B (41.6\%) and C (24.6\%) account for two-thirds of companies, while fewer than 1\% receive C$-$ or D$-$. We use a 60/20/20 company-level split stratified by score (2,587 / 861 / 864).

\paragraph{Metrics.} We report exact-match accuracy (Acc.), ordinal MAE, and quadratic weighted kappa (QWK), our primary metric, which measures chance-corrected agreement with quadratic penalties for ordinal errors. Severe Err.\ measures the proportion of predictions at least two steps from the official score (e.g., predicting C instead of B on the eight-point scale). Brier score and expected calibration error (ECE) assess calibration. Confidence intervals use 500 company-level bootstrap resamples, and model comparisons use 1,000 paired bootstrap resamples.

\begin{figure}[t]
\centering
\includegraphics[width=0.93\linewidth]{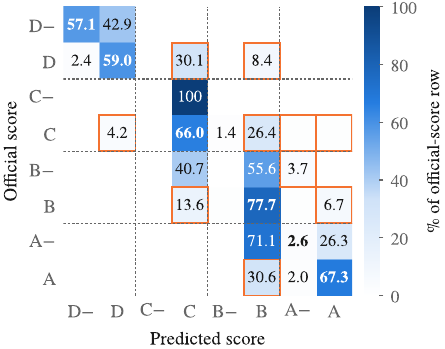}
\caption{Row-normalized confusion matrix of PRISM-CDP (GBT, argmax). Dashed lines separate letter bands, orange boxes indicate severe errors, and cells below 1.2\% are unlabeled.}
\label{fig:confusion}
\end{figure}

\paragraph{Baselines.} As no prior method reconstructs CDP scores, we use standard classifiers as controls, each drawing on a single information source without CDP's content criteria. Learned baselines share PRISM-CDP's GBT configuration \citep{friedman2001greedy} unless otherwise noted. \mbox{\textsc{Majority}} predicts the most frequent score, while \mbox{\textsc{Meta-GBT}} uses company metadata. \mbox{\textsc{Cov-NC}} applies nearest-centroid classification to coverage ratios, whereas \mbox{\textsc{Cov-GBT}} follows CDP's routing and point structure using answered and routed-out point shares by category and level. \mbox{\textsc{Text-NB}} and \mbox{\textsc{Text-GBT}} use hashed response tokens \citep{WeinbergerDLSA09} with Naive Bayes \citep{mccallum1998comparison} and GBT, respectively. \mbox{\textsc{Rubric-GBT}} uses LLM-generated category-level checklists instead of CDP's scoring hierarchy \citep{viswanathan2025checklists}.

\paragraph{Implementation details.} PRISM-CDP runs in Python 3.13 with scikit-learn 1.8 \citep{PedregosaVGMTGBPWDVPCBPD11} on a 16-core AMD Ryzen 9 9950X3D with 94\,GB RAM. Semantic judgments use Qwen 3.7-Plus at temperature 0 with JSON-constrained output, one call per cell across its scored levels, and an acceptance threshold of $\gamma_0=0.7$.  GBT uses 200 trees of depth 4 and a learning rate of 0.05, HistGBT up to 300 rounds of depth 5 with early stopping, and LR an $L_2$-regularized multinomial logistic regression on standardized features. The Ensemble averages their class probabilities. Calibrator hyperparameters remain fixed without tuning.

\begin{figure*}[t]
\centering
\includegraphics[width=\textwidth]{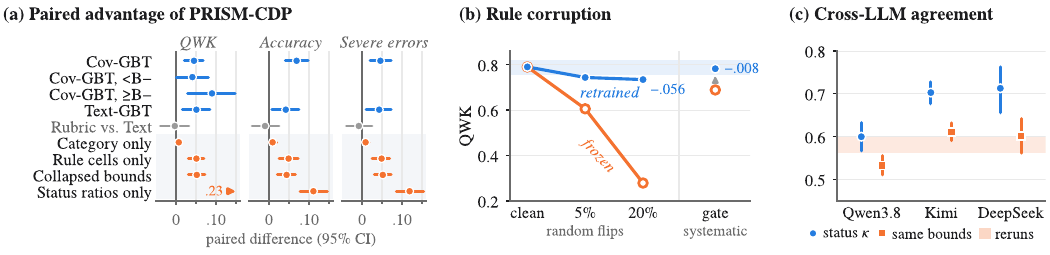}
\caption{(a) Paired bootstrap differences with 95\% CIs, positive when PRISM-CDP (GBT) beats a baseline, the full state beats an ablation (LR), or Rubric beats Text. (b) QWK under random rule flips or an unconditional Disclosure-level gate. (c) Agreement of Qwen3.8-Max, Kimi-K3, and DeepSeek-V4-Pro with Qwen 3.7-Plus on 1,000 semantic cells (197 for DeepSeek).}
\label{fig:analysis}
\end{figure*}

\subsection{Main Results}

\paragraph{Overall comparison.} Input representations better aligned with CDP's scoring logic generally yield higher QWK under the same GBT classifier (Table~\ref{tab:main_results}). Metadata alone underperforms the majority baseline in accuracy, whereas response text performs substantially better. Point-weighted coverage, reflecting CDP's routing and point structure, achieves the highest baseline QWK. The LLM-generated rubric offers no QWK gain over raw text. All PRISM-CDP variants outperform every baseline in QWK, with GBT significantly surpassing the two strongest (paired $p<0.001$). Even linear calibration outperforms all baselines, indicating gains not solely attributable to model capacity. GBT yields the fewest severe errors, while the Ensemble and HistGBT achieve the lowest Brier score and ECE, respectively.

\paragraph{Error structure.} Predictions concentrate near the diagonal, with occasional larger errors, as shown in Figure~\ref{fig:confusion}. Most severe errors involve adjacent letter scores (e.g., A predicted as B), which are two steps apart on the eight-point ordinal scale. Minus scores are rarely predicted, with neither C$-$ nor B$-$ correctly classified. CDP distinguishes letter scores from their minus counterparts using within-level thresholds. With few training examples of minus scores, the calibrator tends to assign interior minus scores to more frequent neighboring scores. Most A$-$ companies are assigned B, whereas D$-$, at the scale's boundary, is recovered much more often.

\paragraph{Robustness.} All industry, sector, and country groups with at least 40 test companies achieve QWK within 0.1 of the overall value (Table~\ref{tab:diagnostics}). Results remain stable across random splits and reweighting. Adding these attributes barely affects QWK, suggesting little additional information beyond the process state. A linear calibrator trained on 10\% of the labels still outperforms every fully trained baseline.

\begin{table}[t]
\centering
\small
\setlength{\tabcolsep}{4pt}
\begin{tabular}{@{}l r@{}}
\toprule
Analysis & Value \\
\midrule
\multicolumn{2}{@{}l}{\textit{Groups with $\ge$40 test companies (QWK range)}} \\
\quad Industry & 0.69--0.82 \\
\quad Sector & 0.77--0.83 \\
\quad Country & 0.74--0.87 \\
\midrule
\multicolumn{2}{@{}l}{\textit{Other diagnostics (QWK)}} \\
\quad Rules + quantile map, no calibrator & 0.668 \\
\quad Six random splits (mean $\pm$ sd) & 0.786 $\pm$ 0.010 \\
\quad LR on 10\% of labels & 0.770 \\
\quad + Country, industry, sector ($\Delta$) & $-$0.003 (n.s.) \\
\quad Industry match-rate reweighting ($|\Delta|$) & $<$0.005 \\
\midrule
\multicolumn{2}{@{}l}{\textit{Questions fixed at lower bound (\% changed)}} \\
\quad Five most influential & 32.5 \\
\quad Five random (mean of 50 draws) & 17.5 \\
\bottomrule
\end{tabular}
\caption{Test-set diagnostics for PRISM-CDP (GBT unless noted). $\Delta$ is
the change from 0.790.}
\label{tab:diagnostics}
\end{table}

\begin{table}[t]
\centering
\small
\setlength{\tabcolsep}{4pt}
\begin{tabular}{@{}l c c c c@{}}
\toprule
Process state (LR) & Acc. & QWK & $\Delta$QWK & Severe \\
\midrule
Full & \textbf{0.625} & \textbf{0.774} & -- & \textbf{0.238} \\
\quad Category intervals only & 0.616 & 0.767 & $-$0.007 & 0.248 \\
\quad Rule-scored cells only & 0.576 & 0.723 & $-$0.051 & 0.287 \\
\quad Collapsed to lower bound & 0.581 & 0.722 & $-$0.052 & 0.291 \\
\quad Status ratios only & 0.514 & 0.540 & $-$0.234 & 0.358 \\
\bottomrule
\end{tabular}
\caption{Ablation of the process state with the calibrator fixed to LR, so
only the representation changes.}
\label{tab:ablation}
\end{table}

\subsection{Ablation and Analysis}

\paragraph{Process-state ablation.} Table~\ref{tab:ablation} and Figure~\ref{fig:analysis}a show significant QWK declines across all ablations. Collapsing intervals to their lower bounds and retaining only rule-scored cells yield comparable declines, indicating contributions from interval information and semantic scoring. Category-level intervals capture most of the signal; cross-level and weighted features add small but significant gains. Response-status ratios alone capture substantially less.

\paragraph{Score bands and rule corruption.} Response completeness predicts scores but saturates at the upper end: nearly all of the most complete companies score B$-$ or above. PRISM-CDP's QWK advantage over \mbox{\textsc{Cov-GBT}} roughly doubles in this score band (Figure~\ref{fig:analysis}a), consistent with management and leadership criteria emphasizing disclosure content over volume. Quantile-mapped rule-executed scores in Table~\ref{tab:diagnostics} capture much of the score ordering without a learned calibrator. Figure~\ref{fig:analysis}b shows that retraining recovers most of the QWK loss from random rule inversions and nearly all from an unconditional Disclosure-level gate. Recalibration compensates for the tested systematic shift, but final-score accuracy can mask systematic rule errors. PRISM-CDP therefore keeps local scores traceable to rules or quoted evidence.

\paragraph{Cross-LLM agreement.} Semantic judgments require validation and confidence of at least $\gamma_0=0.7$ for admission; 10.8\% of cell-level decisions fail these requirements. Figure~\ref{fig:analysis}c shows that three other LLMs broadly agree with Qwen 3.7-Plus on criterion satisfaction, but agreement on accepted bounds is comparable to that across Qwen 3.7-Plus's own reruns. This variability motivates constraining score intervals rather than assigning point scores.

\begin{figure*}[t]
\centering
\includegraphics[width=\textwidth]{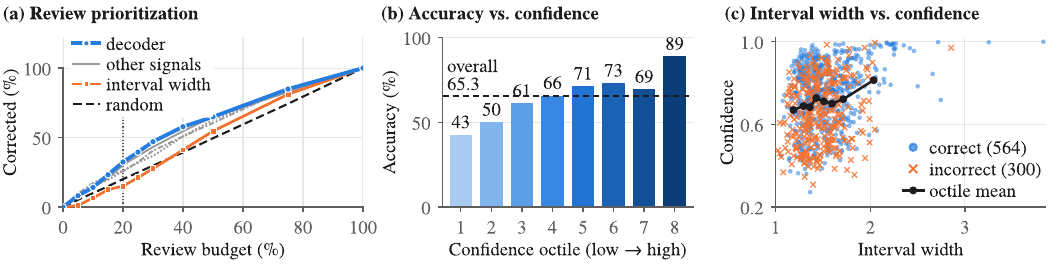}
\caption{Uncertainty of PRISM-CDP (GBT, argmax) on the test set. (a) Severe errors corrected by simulated review (random: mean of 50 runs, other signals: $H_i$, $1-\max_k p_\theta$, $H_i W_i$). (b) Accuracy by octile of confidence $\max_k p_\theta$. (c) $W_i$ vs.\ confidence.}
\label{fig:uncertainty}
\end{figure*}

\begin{table}[t]
\centering
\small
\setlength{\tabcolsep}{2.3pt}
\begin{tabular}{@{}l c c c c@{}}
\toprule
Method & Acc.\ ($\Delta$) & QWK & Severe & $\Delta$Severe \\
\midrule
\mbox{\textsc{Text-GBT}} & 0.486 ($-$.125) & 0.781 & 0.126 & $-$51.0\% \\
\mbox{\textsc{Rubric-GBT}} & 0.441 ($-$.160) & 0.746 & 0.153 & $-$42.3\% \\
\midrule
Collapsed (LR) & 0.438 ($-$.143) & 0.777 & 0.138 & $-$52.6\% \\
Category-only (LR) & 0.456 ($-$.160) & 0.793 & 0.124 & $-$50.0\% \\
\midrule
PRISM-CDP (LR) & 0.462 ($-$.163) & 0.795 & 0.123 & $-$48.3\% \\
PRISM-CDP (HistGBT) & 0.463 ($-$.178) & 0.795 & 0.108 & $-$51.4\% \\
PRISM-CDP (GBT) & \textbf{0.536} ($-$.117) & \textbf{0.812} & 0.119 & $-$44.4\% \\
PRISM-CDP (Ensemble) & 0.478 ($-$.182) & 0.804 & \textbf{0.102} & $-$52.6\% \\
\bottomrule
\end{tabular}
\caption{Expected-score decoding. $\Delta$ is relative to each model's own
argmax decoding (Tables~\ref{tab:main_results} and~\ref{tab:ablation}).
Collapsed and Category-only are the ablations of Table~\ref{tab:ablation}.}
\label{tab:risk_controlled}
\end{table}

\begin{table}[t]
\centering
\small
\setlength{\tabcolsep}{3.2pt}
\begin{tabular}{@{}l r r r r@{}}
\toprule
Rules executed & LLM calls & Tokens & Cost & kWh \\
\midrule
None & 1,310,848 & 5.6B & \$2,652 & 406--2,161 \\
Routing and status & 424,218 & 1.8B & \$858 & 132--699 \\
All (PRISM-CDP) & 94,276 & 401M & \$191 & 29--155 \\
\bottomrule
\end{tabular}
\caption{LLM workload as more public rules are executed.}
\label{tab:cost}
\end{table}

\subsection{Uncertainty and Decision Support}

\paragraph{Expected-score decoding.} Table~\ref{tab:risk_controlled} shows that expected-score decoding roughly halves severe errors for PRISM-CDP and the tested baselines at the cost of exact-match accuracy, without retraining. PRISM-CDP's GBT variant retains the highest accuracy and QWK, while the Ensemble yields the fewest severe errors. Decoding can thus be chosen independently of estimation based on relative error costs.

\paragraph{Simulated review.} We simulate review by replacing argmax predictions from PRISM-CDP's GBT variant with official scores for companies ranked highest by uncertainty. We compare decoder disagreement, posterior entropy $H_i$, $1-\max_k p_\theta(k \mid v_i)$, interval width $W_i$ defined by summing unresolved mass in Eq.~\eqref{eq:process-state} over levels, and $H_i \times W_i$. Figure~\ref{fig:uncertainty}a shows that all signals except $W_i$ outperform random selection at nearly every budget. Decoder disagreement performs best at small budgets: reviewing 20\% of companies corrects about one third of severe errors, a reduction requiring two thirds more reviews with random selection. Even when simulated reviewers misgrade 30\% of reviewed companies by two score levels, ranked review reduces severe errors while random review increases them.

\paragraph{Interval width and question sensitivity.} At small budgets, ranking by $W_i$ underperforms random selection. Figure~\ref{fig:uncertainty}b--c shows that wide intervals often coincide with high confidence, while accuracy generally rises with confidence. Intervals thus capture local scoring uncertainty without necessarily signaling errors, and they serve as calibrator inputs (Table~\ref{tab:ablation}) rather than ranking signals. Predictions are most sensitive to a few unresolved questions, notably Q4.1 on governance, Q7.8 on Scope~3 emissions, and Q4.6.1 on climate policies. Table~\ref{tab:diagnostics} shows that fixing the five most influential at their lower bounds changes nearly twice as many predictions as fixing five random ones. These questions and routing hubs such as Q1.7, which gates 13 downstream questions, are natural candidates for review or additional evidence.

\subsection{Cost and Efficiency}

Without LLM inference, the pipeline runs in about 70 seconds on CPU, and the updated 2025 methodology compiles in 30.6 seconds, or 8.5 incrementally. As Table~\ref{tab:cost} shows, public rule execution cuts LLM calls more than tenfold relative to scoring every cell. At a median 0.31\,Wh per 800-token query \citep{oviedo2025energy}, counting one query per call or per 800 tokens gives an estimated \mbox{29--155}\,kWh, or \mbox{12--62}\,kg CO$_2$ assuming Singapore's 2024 grid emission factor of 0.402\,kg/kWh \citep{ema2024gef}.

\section{Conclusion}
We propose PRISM-CDP, a framework that integrates explicit execution of public scoring rules, evidence-grounded interval modeling, and company-level calibration to reconstruct official CDP scores under coarse supervision. By propagating local score intervals through the scoring hierarchy, PRISM-CDP constructs a process-aligned representation that preserves scoring evidence and uncertainty while enabling learning from company-level scores. Experiments on CDP 2024 Climate Change disclosures demonstrate higher ordinal agreement with official scores than text-, coverage-, and LLM-rubric-based baselines, highlighting the predictive value of process-aligned interval representations beyond disclosure coverage and their effectiveness with limited training labels. Expected-score decoding further reduces severe misgradings across models at the cost of exact-match accuracy, while calibrated posterior uncertainty supports review prioritization in simulation. Future work will extend the scoring graph to incorporate published thresholds and essential criteria, validate local scores and semantic judgments through expert assessment, evaluate human-in-the-loop review in practice, and explore generalization across reporting populations, years, and disclosure frameworks.

\section*{Acknowledgments}
This research is partially supported by Alibaba Group and NTU Singapore through Alibaba-NTU Global e-Sustainability CorpLab (ANGEL). This research is supported, in part, by 1) the Joint NTU-UBC Research Centre of Excellence in Active Living for Healthy Longevity (LILY), 2) Jinan-NTU Green Technology Research Institute (GreenTRI), and 3) the Key Research and Development Program of Shandong Province (Grant No. 2025KJHZ036).

\bibliography{aaai2027}

\clearpage
\appendix
\raggedbottom
\setcounter{secnumdepth}{2}
\setcounter{figure}{0}
\renewcommand{\thefigure}{A\arabic{figure}}
\renewcommand{\thealgorithm}{A\arabic{algorithm}}
\twocolumn[{\centering\LARGE\bfseries Appendix\par\vspace{1.2em}}]

\section{Method Details}

\subsection{Process-State Construction}

The questionnaire, methodology document, category map, and sector weight
tables are compiled once into an acyclic graph $G$ that holds, for each
question, its applicability predicate, its executable scoring rules, its
category, and its level maxima. An edge from $q'$ to $q$ means that a rule
for $q$ reads the response or points of $q'$, and the sector selects which
branch of a routing rule fires, so one graph serves all 18 sectors.
Algorithm~\ref{alg:state} then visits questions in topological order, so
every predecessor a rule consults is processed first, and applicability
follows Eq.~\eqref{eq:applicability}.

\begin{algorithm}[H]
\caption{Process-state construction for company $i$}
\label{alg:state}
\begin{algorithmic}[1]
\REQUIRE Methodology $\mathcal{M}$ with topological order $\pi$ of $G$,
         responses $X_i$, sector $s_i$, confidence floor $\gamma_0$
\ENSURE  Process state $v_i$ and interval width $W_i$
\FORALL{$q$ in $\pi$}
  \STATE $a_{iq}\leftarrow A\big(q,s_i,\{x_{iq'},n_{iq'\ell'}\}_{q'\in
         \mathrm{pre}(q),\,\ell'\in\mathcal L};G\big)$
  \IF{$a_{iq}=0$}
    \STATE $d_{iq\ell}\leftarrow 0$ for all $\ell$, and \textbf{continue}
           \COMMENT{routed out}\label{l:out}
  \ENDIF
  \STATE $d_{iq\ell}\leftarrow m_{q\ell}$ for all $\ell$, and
         $\mathcal{O}\leftarrow\emptyset$
  \FORALL{$\ell$ with $m_{q\ell}>0$}
    \IF{$x_{iq}$ is present and $(q,\ell)$ is fully determined by $R$}
      \STATE $n\leftarrow f_R(x_{iq},\ell;G)$ and
             $I_{iq\ell}\leftarrow[n,n,d_{iq\ell}]$
    \ELSE
      \STATE $I_{iq\ell}\leftarrow[0,d_{iq\ell},d_{iq\ell}]$, and add $\ell$
             to $\mathcal{O}$\label{l:open}
    \ENDIF
  \ENDFOR
  \IF{$x_{iq}$ is present and $\mathcal{O}\neq\emptyset$}
    \STATE $\{(\widehat n_{iq\ell},\textit{status}_{iq\ell},
           \textit{quote}_{iq\ell},\gamma_{iq\ell})\}_{\ell\in\mathcal{O}}
           \leftarrow\textsc{Llm}\big(x_{iq},\{\text{criterion}(q,\ell)\}_{\ell
           \in\mathcal{O}}\big)$\label{l:llm}
    \FORALL{$\ell\in\mathcal{O}$ with $V_{iq\ell}=1$ and
            $\gamma_{iq\ell}\ge\gamma_0$}
      \STATE $B_{iq\ell}\leftarrow[\widehat n_{iq\ell},d_{iq\ell},d_{iq\ell}]$
             if $\textit{status}_{iq\ell}\neq\textsf{not satisfied}$, else
             $[0,\widehat n_{iq\ell},d_{iq\ell}]$\label{l:bound}
      \STATE $I_{iq\ell}\leftarrow I_{iq\ell}\cap B_{iq\ell}$ unless the
             bounds would cross \COMMENT{Eq.~\eqref{eq:interval-update}}\label{l:cap}
    \ENDFOR
  \ENDIF
\ENDFOR
\STATE compute $[\mathrm{Score}^l_{i\ell},\mathrm{Score}^u_{i\ell}]$ for
       each $\ell$ \COMMENT{Eqs.~\eqref{eq:oplus}--\eqref{eq:weighted-agg}}
\STATE $W_i\leftarrow\sum_{\ell}(\mathrm{Score}^{u}_{i\ell}
        -\mathrm{Score}^{l}_{i\ell})$\label{l:W}
\STATE \textbf{return} $v_i$ of Eq.~\eqref{eq:process-state} and $W_i$
\end{algorithmic}
\end{algorithm}

A routed-out cell leaves both the numerator and the denominator
(line~\ref{l:out}). An applicable cell that the rules cannot settle starts
at $[0,d_{iq\ell},d_{iq\ell}]$ (line~\ref{l:open}). For an unanswered
question this lower bound is CDP's zero, and the upper bound records what an
answer could have earned, since an empty cell in our corpus may also reflect
evidence that did not reach us. For an answered question with open levels,
one LLM call returns a judgment for every open level (line~\ref{l:llm}).
Validation $V_{iq\ell}=1$ requires the quote to appear in $x_{iq}$, the
estimate to lie in $[0,d_{iq\ell}]$, and the status to agree with the
estimate and with resolved predecessors. Partially satisfied judgments count
as positive (line~\ref{l:bound}), and a judgment that would make the bounds
cross is discarded rather than resolved (line~\ref{l:cap}), a safeguard
that a single judgment on a full-range interval never triggers. Each accepted
judgment therefore only narrows an interval. Because the denominators are
fixed and the weights non-negative, the level-score bounds enclose the level
score of Eq.~\eqref{eq:level-score} and coincide with it when every interval
is a singleton. The interval width $W_i$ (line~\ref{l:W}) sums the width of
these bounds over the four levels, that is, the category unresolved masses
of Eq.~\eqref{eq:process-state} weighted as in Eq.~\eqref{eq:weighted-agg}.
It lies in $[0,4]$, is zero when every local score is resolved, and is the
$W_i$ of Figure~\ref{fig:uncertainty}.

\subsection{Calibration, Decoding, and Simulated Review}

The calibrator $p_\theta(k\mid v_i)$ of Eq.~\eqref{eq:calibrator} is fitted
on the training split with fixed hyperparameters. It covers the published
thresholds, essential criteria, and other parts of $T$ not compiled into the
graph, while applicability, compiled rules, aggregation, and weighting stay
fixed. Argmax and expected-score decoding (Eqs.~\eqref{eq:argmax-decision}
and~\eqref{eq:ord-decision}) read the same $p_\theta$, so a deployment can
choose between them by the relative cost of exact-score misses and
multi-score errors. To simulate review with a budget $b$, test companies are
ranked by one signal, namely entropy $H_j$, $1-\max_k p_\theta(k\mid v_j)$,
disagreement between the two decoders, $W_j$, or $H_j\times W_j$, and the
argmax predictions of the top $\lceil bM\rceil$ of the $M$ test companies are
replaced by their official scores. Random selection, averaged over 50 runs,
is the control. $W_j$ measures how much of a score is unresolved, not
whether resolving it could change the score, which is why it trails the
posterior-based signals in Figure~\ref{fig:uncertainty}(a).

\begin{figure*}[!t]
    \centering
    \includegraphics[width=1\linewidth]{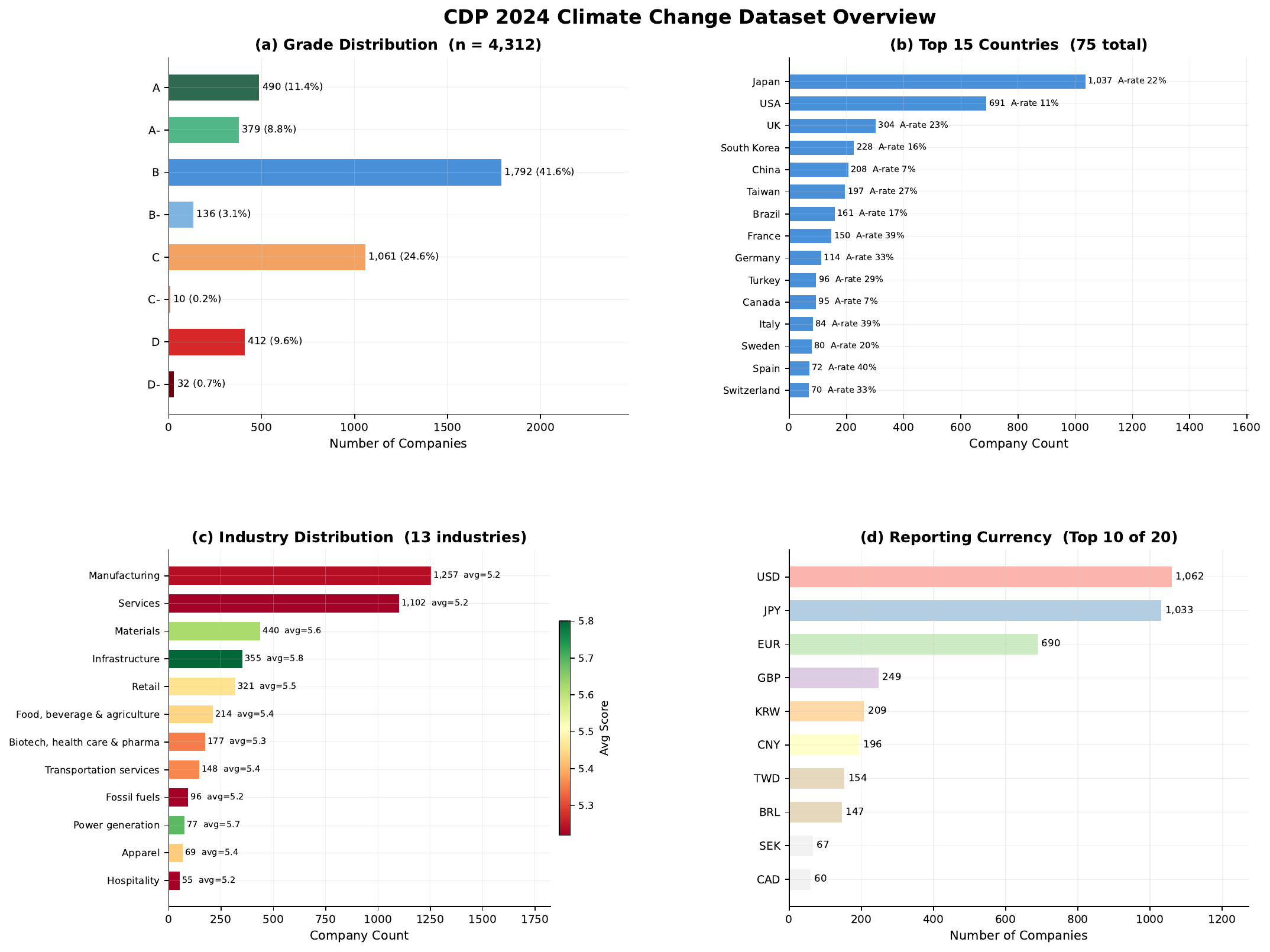}
    \caption{Composition of the CDP 2024 Climate Change corpus:
(a) official score distribution over the 4,312 companies,
(b) the fifteen most represented of 75 countries, annotated with the share
awarded an A, (c) industry composition with mean score, coded from 1 (D$-$)
to 8 (A), and (d) the ten most common of 20 reporting currencies.}
    \label{fig:app-dataset-overview}
\end{figure*}

\begin{figure*}[!t]
    \centering
    \includegraphics[width=1\linewidth]{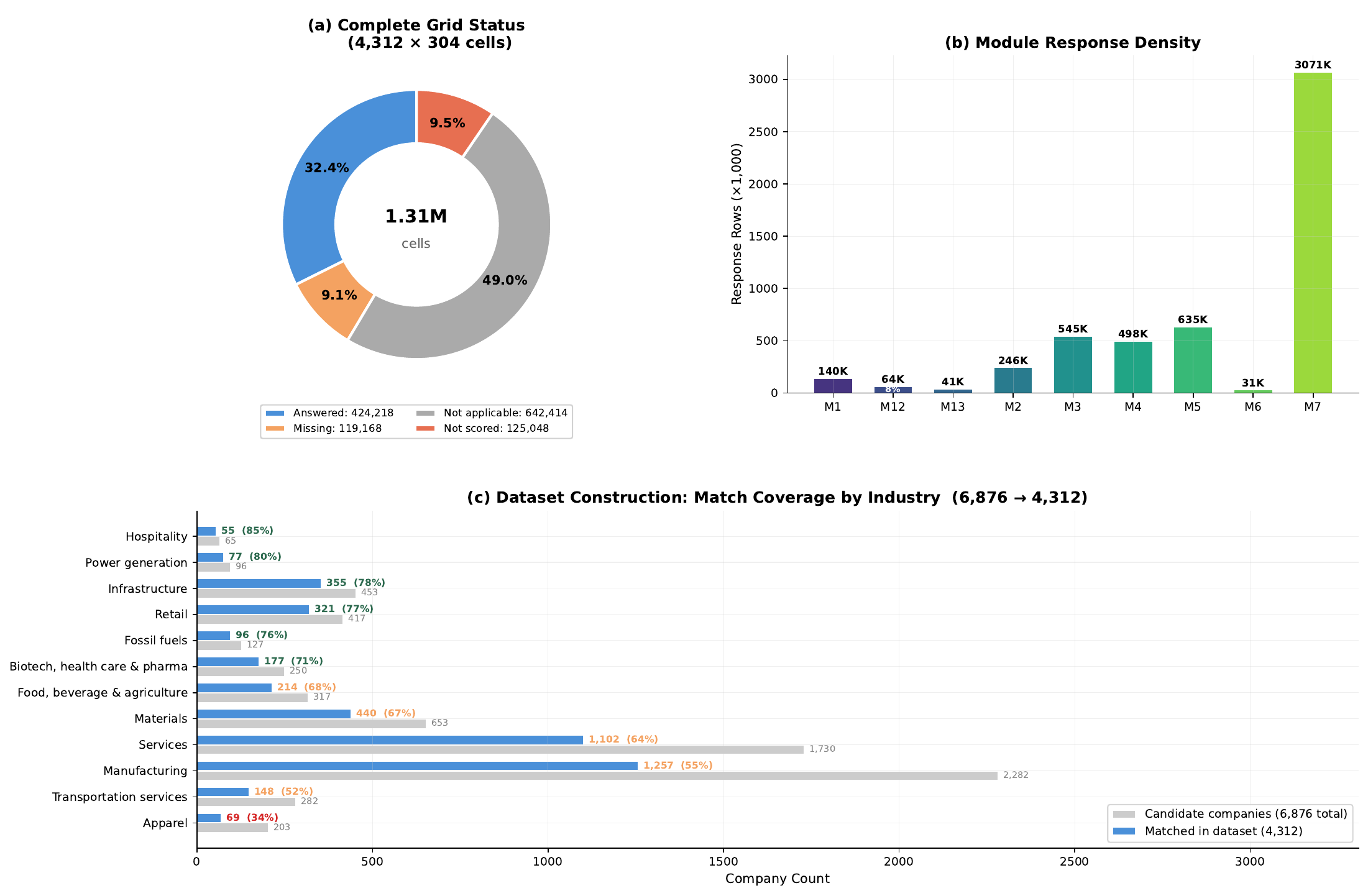}
    \caption{Structure of the company--question grid: (a) status composition of
all 1,310,848 cells, (b) response rows contributed by each questionnaire
module, and (c) industry-wise coverage of the 4,312 companies relative to
6,876 candidate companies.}
    \label{fig:app-grid-structure}
\end{figure*}

\section{Dataset Characterization}

Figures~\ref{fig:app-dataset-overview} and~\ref{fig:app-grid-structure}
describe the corpus, which contains all 4,312 companies in the licensed CDP
2024 data with both a Climate Change response and an official score. They
span 75 countries and 20 reporting currencies, but the labels are heavily
concentrated. B and C alone account for 66.2\%, while C$-$ (0.2\%) and D$-$
(0.7\%) are almost absent. Company attributes carry little of the variation
that the score itself tracks. With scores coded from 1 (D$-$) to 8 (A), mean
score by industry spans only 5.2 to 5.8, a band narrower than one score step,
so industry membership does not separate an A from a B. Among the 15 most
represented countries, A-rates vary more widely, from 7\% (China, Canada) to
40\% (Spain), but this variation may reflect company size, regulatory
regime, or reporting maturity, none of which the methodology scores
directly. Figure~\ref{fig:app-grid-structure}(a) shows that the task is also
not classification over a dense matrix. Of 1,310,848 cells, 49.0\% are not
applicable and a further 9.5\% are not scored, so more than half the grid
never enters a denominator, and only 32.4\% are answered and scored. The
9.1\% that are applicable but unanswered sit between these cases, since a
company that skipped an item it was routed into has neither earned points
nor been excused from them. Response volume is equally uneven, with module M7
contributing 3.07M of the 5.27M response rows, more than all other modules
combined. Coverage relative to the candidate companies in
Figure~\ref{fig:app-grid-structure}(c) ranges from 34\% (Apparel) to 85\%
(Hospitality), so industries with higher coverage are over-represented,
although reweighting by this rate changes QWK by less than 0.005
(Table~\ref{tab:diagnostics}).

\begin{figure}[!t]
    \centering
    \includegraphics[width=1\linewidth]{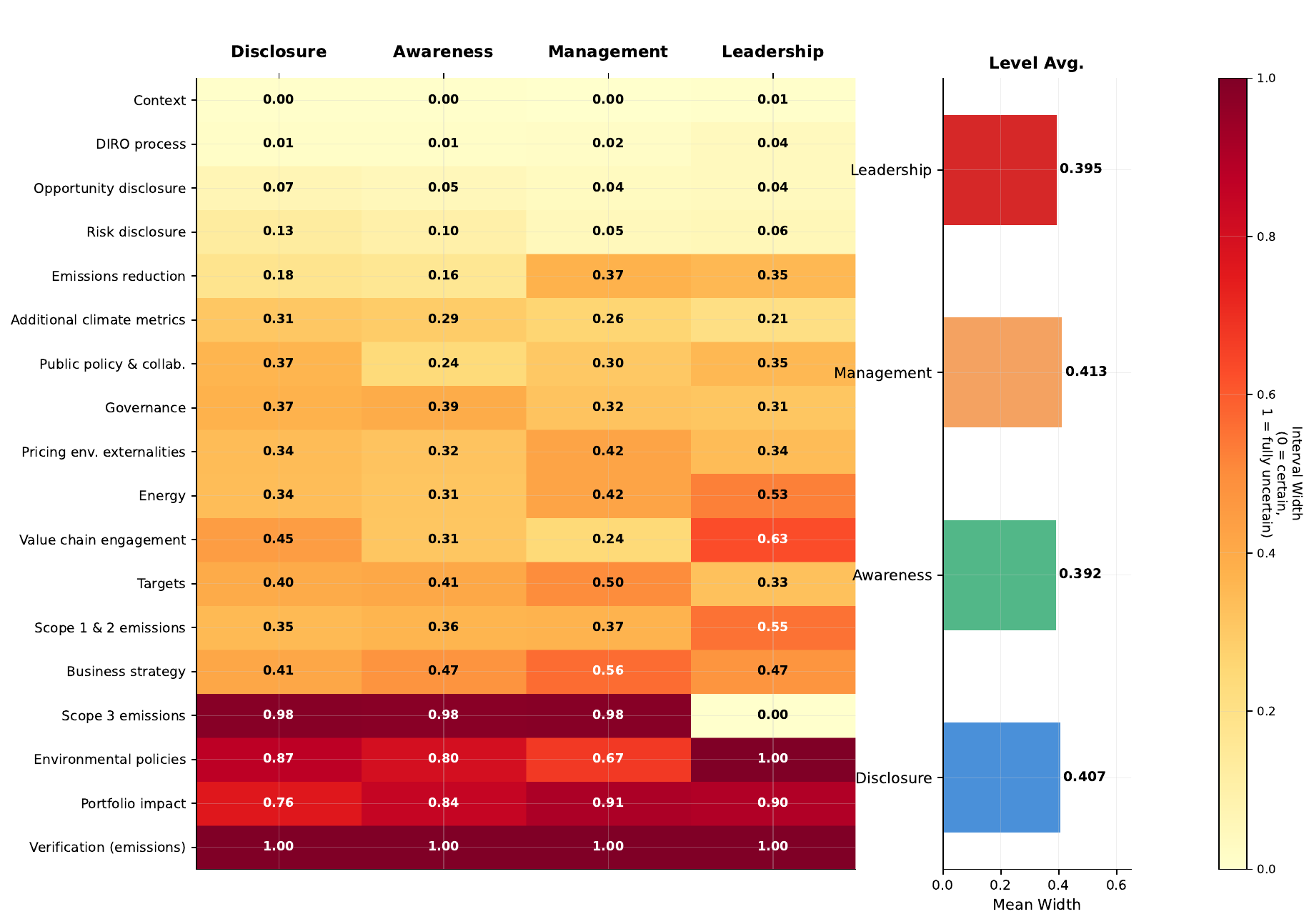}
    \caption{Mean unresolved mass after aggregation, by scoring category and
DAML level, with level averages at right.}
    \label{fig:app-interval-width}
\end{figure}

Figure~\ref{fig:app-interval-width} shows where the unresolved mass carried
by the interval representation lies. The level averages are almost constant,
from 0.392 at Awareness to 0.413 at Management, yet the per-category picture
spans the full scale. Categories driven by routing and explicit selections
are effectively closed. Context and the DIRO (dependencies, impacts, risks,
and opportunities) process retain at most 0.04, and Risk and Opportunity
disclosure at most 0.13. The unresolved mass instead concentrates in a few
categories whose criteria turn on qualitative judgment or on evidence that
may be absent from the response. Verification (emissions) stays at 1.00 at
every level, Portfolio impact ranges from 0.76 to 0.91, Environmental
policies from 0.67 to 1.00, and Scope 3 emissions reaches 0.98 at
Disclosure, Awareness, and Management. The unresolved mass is therefore not
a uniform hedge across the questionnaire but concentrates where the public
rules leave the score open. The flat level averages alongside this
dispersion also show that a scalar summary such as $W_i$ discards most of
this structure, whereas the per-category triples $\psi(I_{ic\ell})$ preserve
which categories remain open and by how much.

\begin{figure*}[!t]
    \centering
    \includegraphics[width=1\linewidth]{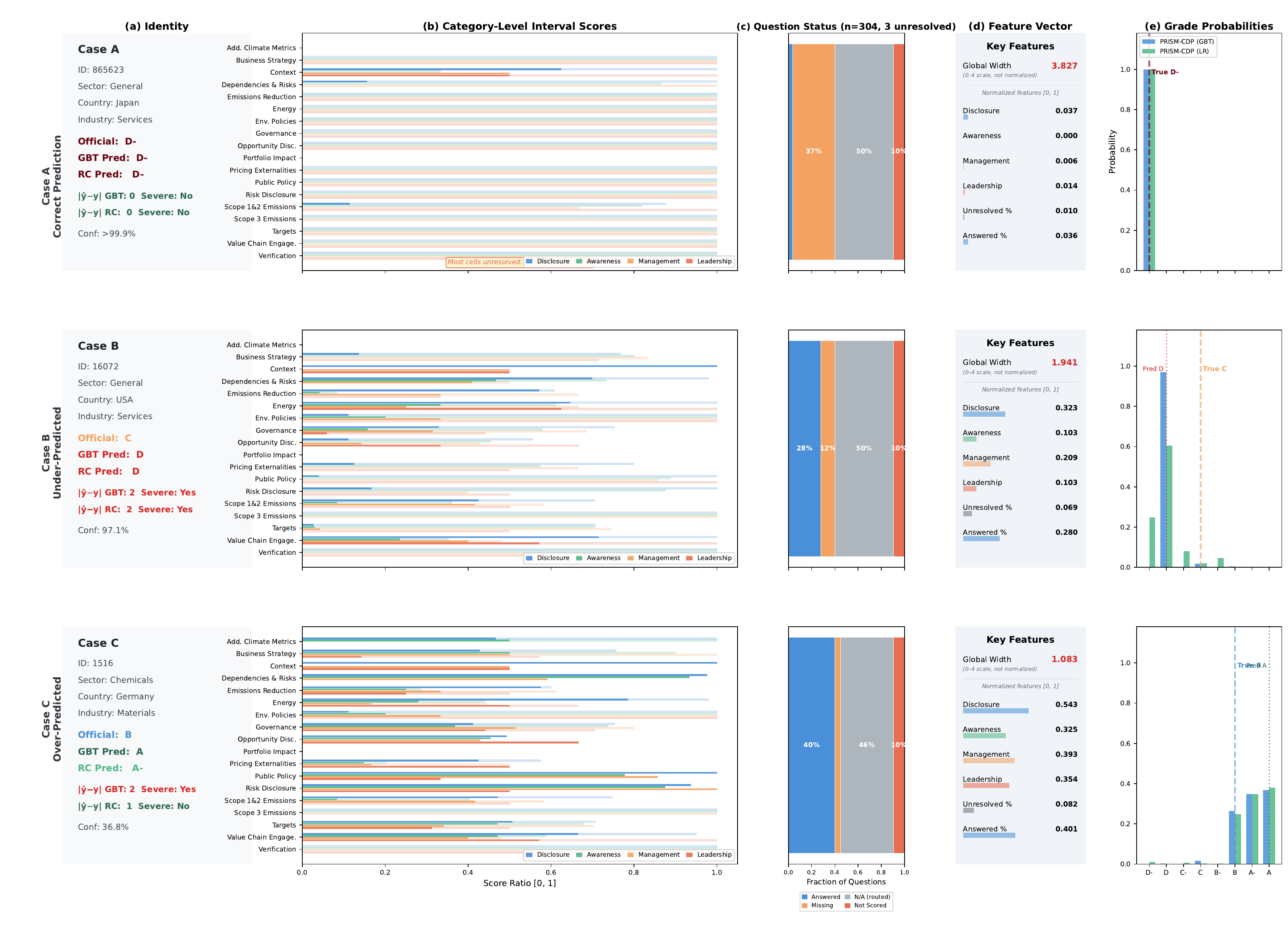}
    \caption{End-to-end scoring traces for three test companies. (a) Identity
and predictions under argmax and expected-score decoding (RC), (b)
category-level interval scores at all four DAML levels, where the solid bar
is the lower share and the pale extension the unresolved remainder, (c) the
status composition of each company's 304 questions, (d) selected
process-state features, and (e) the score distributions produced by two
calibrators.}
    \label{fig:app-case-studies}
\end{figure*}

\section{Case Studies}

Figure~\ref{fig:app-case-studies} follows three test companies through the
full pipeline, from cell statuses to a final score distribution. Case A is a
Japanese services company that answered almost nothing. Of its questions,
37\% are applicable but unanswered and only 3\% are answered, so panel (b) is
almost entirely pale, with every category spanning nearly its full range at
every level. Its interval width $W_i$ of 3.827 is close to the maximum of
4.0, yet the calibrator assigns the correct score D$-$ with confidence above
99.9\%. The two are consistent. The lower shares are near zero at all four
levels, and most of its open cells are applicable but unanswered, which CDP
scores at zero, so the lower bounds already describe its official position.
Ranking companies by interval width alone would therefore send such
correctly scored cases to review.

Case B is a failure that the uncertainty signals miss. This United States
services company answered 28\% of its questions and reaches moderate lower
shares, in particular 0.323 at Disclosure, but the calibrator places 97\% of
its probability mass on D against an official score of C, a two-score error.
Every uncertainty signal is quiet here. Its interval width of 1.941 is
unremarkable, confidence is high, and the two decoding rules agree, so
expected-score decoding reproduces the same error rather than correcting it.
Such cases show why expert review remains necessary and why we report
severe-error rates alongside aggregate agreement.

Case C shows the mechanism that does work. This German chemicals company
answered 40\% of its questions, and its probability mass is spread across B,
A$-$, and A, with the top score reaching only 36.8\%. Argmax decoding takes
A, two scores above the official B and therefore a severe error, whereas
expected-score decoding returns A$-$ and reduces it to a single-score miss.
The two rules disagree, and low confidence coincides with that disagreement,
so uncertainty-guided ranking places this company early in a review queue.
Two further details are visible across the three rows. Sector routing
matters, as Case C is routed out of 46\% of its questions against 50\% for
the two General-sector companies. Verification also stays fully unresolved
for all three, matching Figure~\ref{fig:app-interval-width}. Finally,
interval width tracks unanswered questions rather than semantic ones, since
Case A carries only 3 semantically unresolved cells at a width of 3.827
while Case C carries 25 at a width of 1.083. Uncertainty about a score and
workload for the LLM are therefore distinct quantities, and the companies
that cost the least to process can carry the widest intervals.


\end{document}